\documentclass[letterpaper]{article} 
\usepackage[preprint]{aaai2027}  
\usepackage[hyphens]{url}  
\usepackage{graphicx} 
\usepackage{natbib}  
\usepackage{caption} 
\usepackage{booktabs}
\usepackage{amsmath}
\usepackage{amssymb}
\usepackage{array}
\usepackage{multirow}

\ifdefined\pdfsuppresswarningpagegroup
\fi

\newcommand{\cmark}{\(\checkmark\)}
\newcommand{\pmark}{\(\triangle\)}
\newcommand{\xmark}{\(\times\)}
\newcolumntype{C}[1]{>{\centering\arraybackslash}p{#1}}
\newcolumntype{R}[1]{>{\raggedleft\arraybackslash}p{#1}}
\newcommand{\runinheading}[1]{\paragraph{#1}\hspace{-0.5em}}

\title{From Local Edits to Repository Closure: A Benchmark and Evolved Skills for LaTeX Authoring Agents}
\author{
Ruohan Xu\textsuperscript{\rm 1,2},
Anjie Xu\textsuperscript{\rm 1,3,4},
Leye Wang\textsuperscript{\rm 1,3}\corresponding
}
\affiliations{
\textsuperscript{\rm 1}Key Lab of High Confidence Software Technologies (Peking University), Ministry of Education, China\\
\textsuperscript{\rm 2}School of Electronics Engineering and Computer Science, Peking University, Beijing, China\\
\textsuperscript{\rm 3}School of Computer Science, Peking University, Beijing, China\\
\textsuperscript{\rm 4}Zhongguancun Academy, Beijing, China\\
2400012882@stu.pku.edu.cn, anjiexu@stu.pku.edu.cn, leyewang@pku.edu.cn
}

\begin{document}

\maketitle

\begin{abstract}
Current large language model agents can perform local LaTeX edits, but they struggle to maintain consistency across paper repositories. Open-loop editing also lacks mechanisms for continuous verification and correction. We define reliable scientific writing as preserving valid content while achieving Run Closure, Synchronization Closure, and Delivery Closure. Within this framework, we introduce TexAgent-Skills, which provides detailed LaTeX domain knowledge, establishes a closed-loop verification workflow, and evolves through failure feedback. To evaluate agents' closed-loop authoring capabilities, we construct TexAgentBench with 750 repository-level cases across six task families and 21 subtypes. Across three agent--model configurations, TexAgent-Skills improves average Completion on TexAgentBench from 0.614 under the No skill condition to 0.856. These results show that closed-loop verification helps improve the reliability of LaTeX authoring.
\end{abstract}

\begin{links}
\link{Code}{https://github.com/xrh917/Texagent-aaai}
\end{links}

\section{Introduction}

\begin{figure}[t]
\centering
\includegraphics[width=\columnwidth]{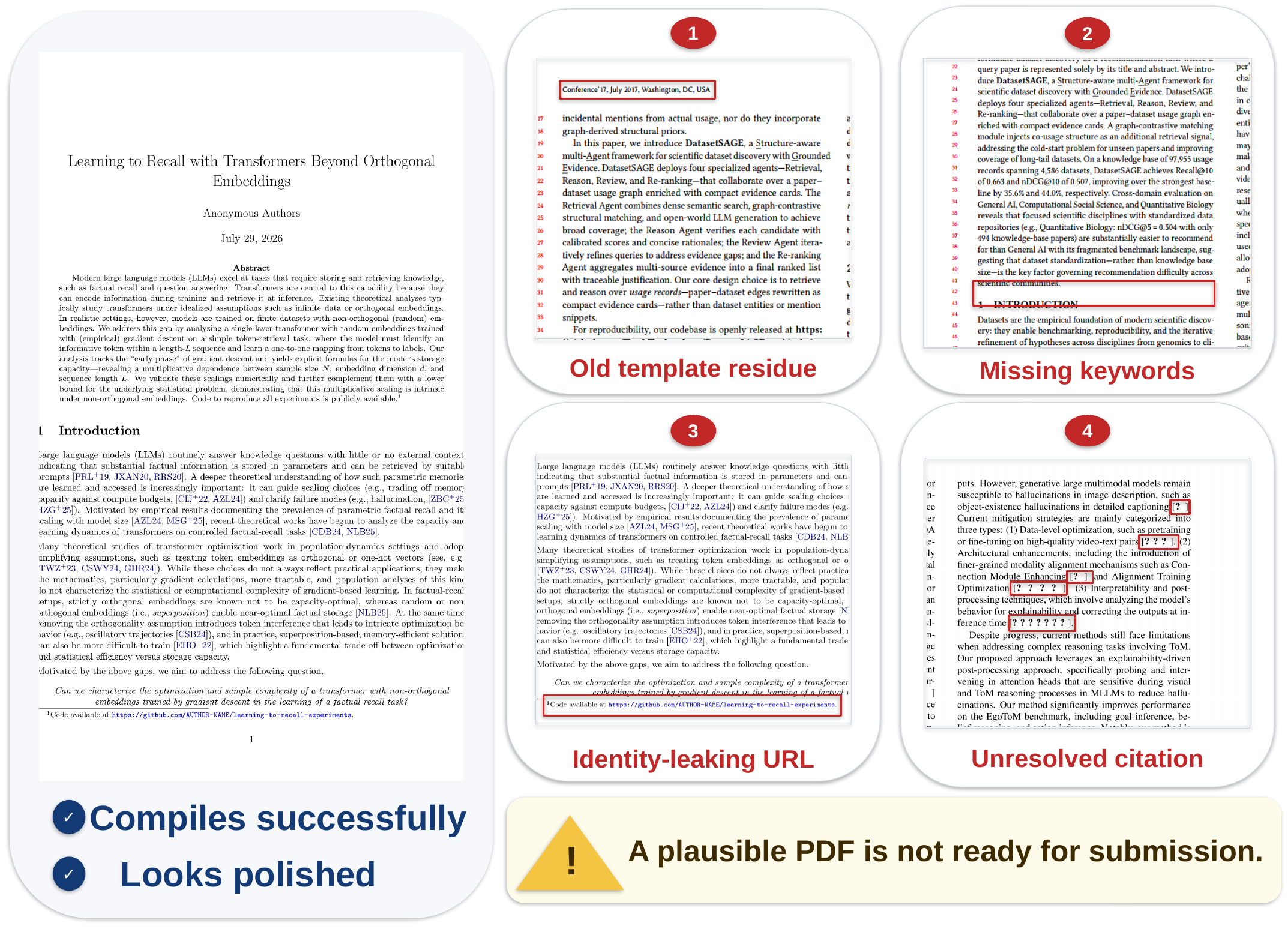}
\caption{Illustrative examples of submission-readiness failures. A paper can
compile and look ready, yet retain a stale venue footer, omit required
keywords, reveal author identity through a repository URL, and contain an
unresolved citation.}
\label{fig:submission-readiness-case}
\end{figure}

LaTeX is a document preparation system built on TeX and widely used to
typeset scientific papers~\cite{lamport1994latex}, but current language-model
agents often struggle to complete LaTeX tasks reliably.
For example, a researcher may ask an agent to prepare a LaTeX paper for
conference submission. The agent returns a PDF and claims that the task is
complete. Yet an outdated ICML 2021 venue footer remains in the PDF, the
required keywords section is missing, a GitHub URL reveals the authors'
identities in the anonymous submission, and a citation remains unresolved in
the build log (Figure~\ref{fig:submission-readiness-case}); the paper can
compile successfully, yet fail to meet the submission requirements.

\begin{table*}[!t]
\centering
 {\footnotesize
\setlength{\tabcolsep}{2pt}
\renewcommand{\arraystretch}{1.08}
\begin{tabular*}{\textwidth}{@{\extracolsep{\fill}}@{}p{0.23\textwidth}*{9}{c}@{}}
\toprule
& \multicolumn{3}{c}{\textbf{Benchmark scope}} &
\multicolumn{3}{c}{\textbf{Task objective}} &
\multicolumn{3}{c}{\textbf{Evaluation evidence}} \\
\cmidrule(lr){2-4}\cmidrule(lr){5-7}\cmidrule(lr){8-10}
\textbf{Work} & \textbf{Existing} & \textbf{Cross-file} & \textbf{Visual} &
\textbf{Analyze} & \textbf{Generate} & \textbf{Revise} &
\textbf{Executable} & \textbf{Integrity} & \textbf{Criterion} \\
\midrule
TeXpert~\citeyearpar{kale2025texpert}
& \xmark & \xmark & \xmark & \xmark & \cmark & \xmark & \xmark & \xmark & \pmark \\
LaTeXBench~\citeyearpar{gangwani2025latexbench}
& \xmark & \xmark & \xmark & \cmark & \cmark & \cmark & \xmark & \cmark & \pmark \\
Image2Struct~\citeyearpar{roberts2024image2struct}
& \xmark & \xmark & \cmark & \xmark & \cmark & \xmark & \cmark & \xmark & \cmark \\
PaperFit~\citeyearpar{yu2026paperfit}
& \cmark & \pmark & \cmark & \pmark & \xmark & \cmark & \cmark & \cmark & \cmark \\
PaperWritingBench~\citeyearpar{song2026paperwritingbench}
& \xmark & \pmark & \cmark & \xmark & \cmark & \xmark & \pmark & \xmark & \cmark \\
\textbf{TexAgentBench}
& \cmark & \cmark & \cmark & \cmark & \cmark & \cmark & \cmark & \cmark & \cmark \\
\bottomrule
\end{tabular*}
}
\caption{Protocol-based coverage of representative scientific-document
benchmarks. For scope and objectives, \cmark~marks a dedicated task category
or required interaction, \pmark~marks partial or indirect coverage, and
\xmark~marks no official requirement. For evaluation evidence, \cmark~marks a
separately scored criterion, \pmark~marks indirect or holistic assessment,
and \xmark~marks unscored evidence.}
\label{tab:coverage-comparison}
\end{table*}

Existing approaches to LaTeX authoring fall into three categories.
\textbf{Rule- or script-based methods} use predefined rules to transform
source code and inspect files and build logs, but cannot perceive rendered
visual output~\cite{yu2026paperfit}.
\textbf{LLM-based methods} perform open-loop edits and struggle to reliably
follow a closed-loop process of checking and revision, making it difficult
to ensure that the full task is completed~\cite{yu2026paperfit}.
\textbf{Task-specific methods} provide workflows for manuscript
generation~\cite{song2026paperorchestra}, compilation and
conversion~\cite{awesome_latex_skills,paper_compile_skill}, or visual
typesetting optimization~\cite{yu2026paperfit}. These workflows are designed
for specific objectives and have limited coverage of broader authoring needs.

Overall, existing methods give insufficient attention to task completion
across complete paper repositories. Maintaining consistency among related
content and verifying all task requirements in a closed loop remain challenges.

Repository-level software engineering work provides a useful precedent.
SWE-bench evaluates issue resolution in complete code repositories, while
SWE-agent enables agents to inspect and modify projects in their full
context~\cite{jimenez2024swebenchlanguagemodelsresolve,yang2024sweagent}.
Building on this core principle, we take the complete paper repository as
the unit of work and define reliable LaTeX task completion as preserving
valid content while achieving Run Closure, Synchronization Closure, and
Delivery Closure.

\begin{figure*}[!t]
\centering
\includegraphics[width=\textwidth]{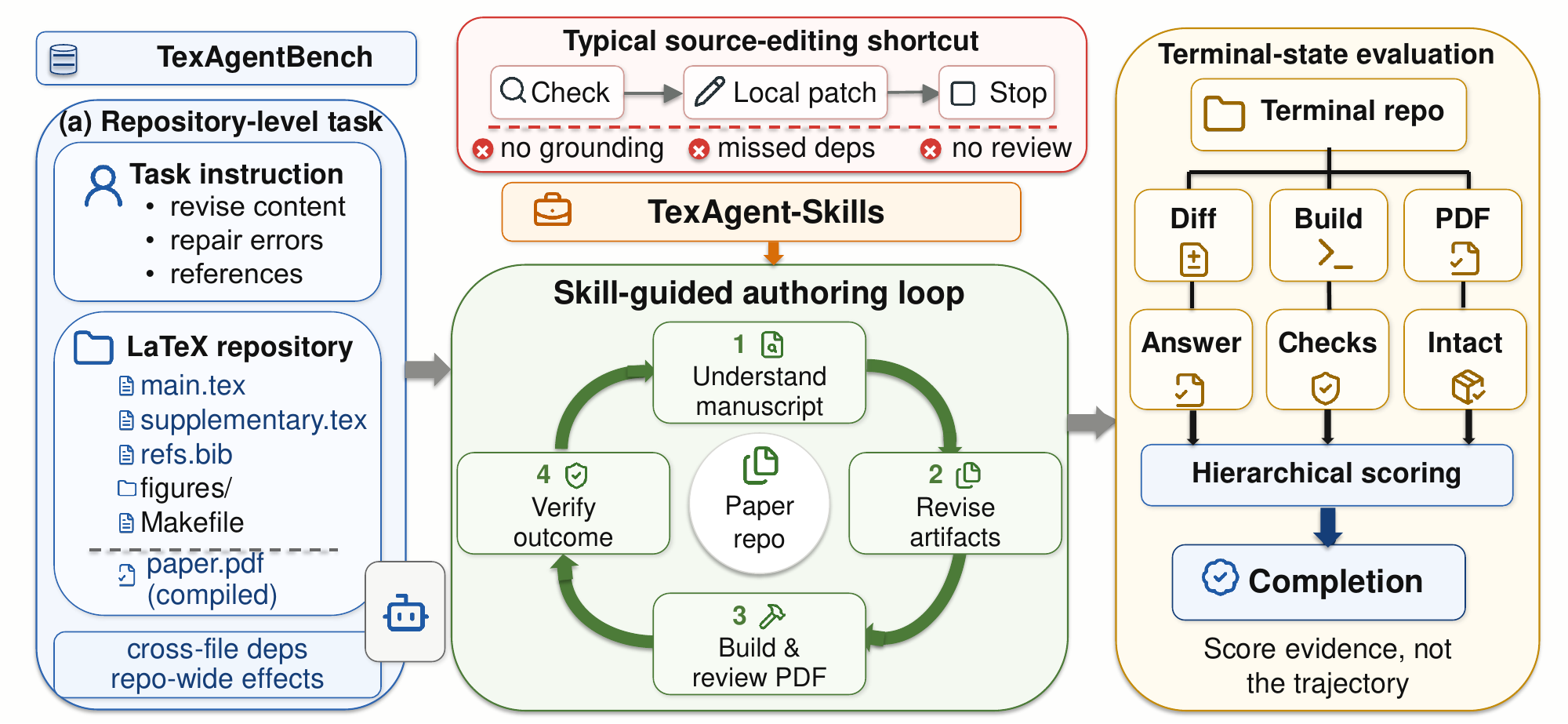}
\caption{TexAgent workflow from repository grounding and connected-artifact revision to terminal verification and evidence-based Completion scoring.}
\label{fig:texagent-overview}
\end{figure*}

To this end, we introduce TexAgent-Skills, which provides LaTeX domain
knowledge and a closed-loop verification workflow, and improves through
failure feedback to support authoring and maintenance across complete paper
repositories. Figure~\ref{fig:texagent-overview} summarizes its workflow and
evaluation.

We also introduce TexAgentBench, a benchmark for evaluating diverse LaTeX
authoring and maintenance tasks over complete paper repositories.

To describe benchmark breadth, we ask three simple questions: What does the
agent work with? What must the agent do? How do we determine whether it
succeeds? These questions correspond to benchmark scope, task objective, and
evaluation evidence.

For scope, we consider whether the agent works on an existing paper,
coordinates multiple related files, and uses visual information such as the
rendered PDF. For objective, we consider whether the agent analyzes, generates,
or revises a paper. For evaluation, we consider whether the result compiles or
renders, whether the paper remains consistent, and whether each task requirement
is checked separately. Table~\ref{tab:coverage-comparison} compares
representative benchmarks along these dimensions.

Our contributions are threefold:

\noindent\textbf{1. Problem formulation.}
We formulate repository-level LaTeX completion through Run, Synchronization,
and Delivery Closure, subject to Preservation constraints.

\noindent\textbf{2. Skill evolution.}
We develop TexAgent-Skills through failure-driven revisions to instructions,
workflows, and executable checks, validated on held-out repositories.

\noindent\textbf{3. Benchmark.}
We introduce TexAgentBench, comprising 750 repository-level tasks across six
families and 21 subtypes, with requirement-level terminal-state evaluation.

\section{Related Work}
\label{sec:related-work}

\noindent\textbf{LaTeX benchmarks.}\par
\noindent Existing scientific-document benchmarks evaluate focused stages of document
authoring and processing, including local LaTeX generation and
reconstruction~\cite{kale2025texpert,gangwani2025latexbench,jung2024mathbridge,jung2024texbleu},
document recognition and
parsing~\cite{deng2016markup,blecher2022latexocr,roberts2024image2struct,blecher2023nougat,poznanski2025olmocr},
and rendered-document understanding.
ChatPD~\cite{xu2025chatpd} extracts dataset information from scientific papers
and constructs a paper--dataset network to support dataset discovery.
PaperFit~\cite{yu2026paperfit} and
LaTeXTrans~\cite{zhu2025latextrans} both operate on existing documents, but
focus respectively on layout maintenance through a compile--render--inspect
loop and structured translation across multiple source files. PaperOrchestra~\cite{song2026paperorchestra}
and PaperWritingBench~\cite{song2026paperwritingbench} instead evaluate
manuscript generation from preparatory materials. TexAgentBench adopts a
different unit of work: the complete paper repository. It evaluates an agent's
ability to inspect and modify this repository under a common terminal-state
protocol.

\noindent\textbf{Repository agent benchmarks.}\par
\noindent Repository-level software-agent benchmarks, systems, and baselines such as
SWE-bench, SWE-agent, Agentless, OpenHands, RepoBench, and RepoExec~\cite{jimenez2024swebenchlanguagemodelsresolve,yang2024sweagent,xia2024agentless,wang2024openhands,liu2023repobench,hai2024repoexec}
evaluate agents in larger project contexts. They establish the value of treating
the repository, rather than an isolated file, as the unit of work.
TexAgentBench combines this repository-level perspective with the requirements
of successful LaTeX authoring to form a repository-level evaluation protocol.

\noindent\textbf{LaTeX skills and skill evolution.}\par
\noindent Existing LaTeX skills organize domain knowledge, procedures, and
supporting tools into reusable capabilities for document generation,
compilation, conversion, and research writing~\cite{awesome_latex_skills,latex_document_skill,latex_arxiv_skill,paper_compile_skill}.
However, these procedures offer limited coverage of coordinated cross-file
changes and complete delivery requirements, leaving agents to coordinate
steps and determine whether the task is complete. TexAgent-Skills supports
diverse authoring and maintenance tasks across complete paper repositories
through a unified workflow. It covers cross-artifact result synchronization,
delayed build repair, and submission readiness review, using compilation and
visual feedback to iteratively check and correct results.

Skill-evolution research studies how reusable rules and workflows can be
improved through experience. ExpeL extracts natural-language guidance from
task experience, while Agent Workflow Memory induces reusable workflows to
guide subsequent actions~\cite{zhao2024expel,wang2025agentworkflowmemory}.
We draw on this idea to revise instructions, adjust workflows, and add
executable checks based on recurring failures, validating the improvements
on held-out repositories.

\section{TexAgentBench}
\label{sec:benchmark}

\subsection{Problem Formulation and Task Taxonomy}
\label{sec:problem-formulation}

TexAgentBench evaluates whether an agent can understand and update a complete
LaTeX paper repository. The agent receives a paper repository and task instructions and submits
an updated repository or an answer; evaluation checks the final repository,
answer, and relevant rendered outputs against the task requirements.

A solver receives the starting repository \(R_0\), task instruction \(I\),
final-result requirements \(\Omega\), and skill package \(\kappa\). Its
policy \(\pi_\kappa\) produces
\[
(R_T,a_T)=\pi_\kappa(R_0,I,\Omega),
\]
where \(R_T\) is the final repository state and \(a_T\) is the final answer.
We check the applicable output against \(\Omega\). The solver chooses which
files to edit and how. No skill sets \(\kappa=\varnothing\). For each case
and agent--model configuration, only \(\kappa\) varies across conditions.

\begin{figure*}[!t]
\centering
\includegraphics[width=\textwidth]{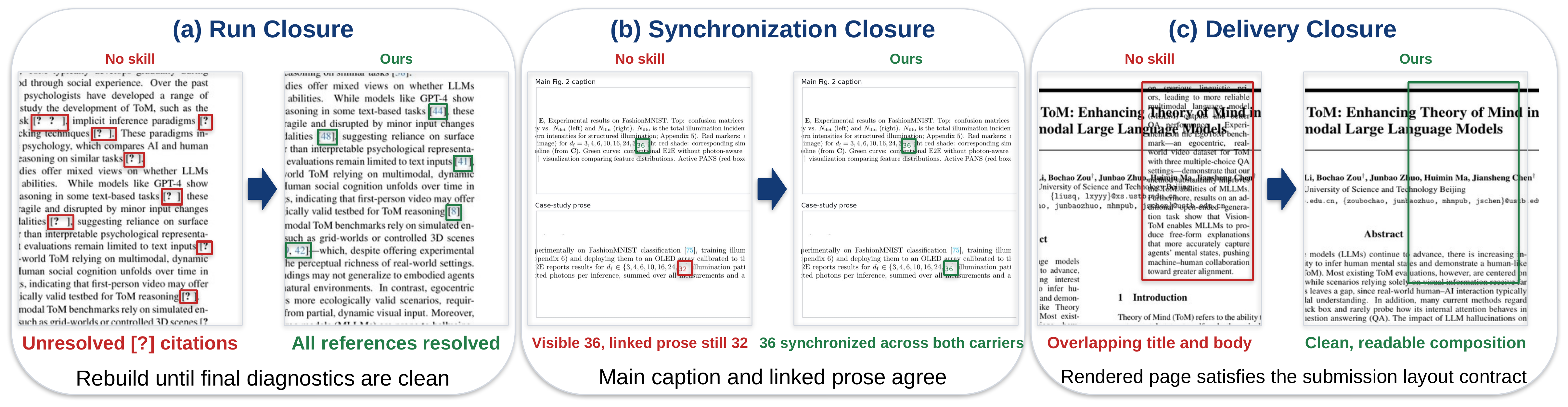}
\caption{Representative terminal-state failures and repairs for the three
closures. Run Closure requires clean final diagnostics; Synchronization Closure
requires linked source and rendered artifacts to agree; Delivery Closure
requires the rendered artifact to satisfy the submission contract.}
\label{fig:closure-examples}
\end{figure*}

\runinheading{Terminal-state properties.}
We characterize a paper repository's terminal state through three forms of
closure. \textbf{Run Closure} requires the configured build to complete and all
task-relevant diagnostics in the final log to be resolved.
Figure~\ref{fig:closure-examples}(a) contrasts unresolved citation diagnostics
with a rebuilt paper in which all references resolve. \textbf{Synchronization
Closure} requires all relevant source files, configuration, and rendered
artifacts to agree. Figure~\ref{fig:closure-examples}(b) shows a value updated
to 36 in the main caption while its linked prose still reports 32, followed by a
repair that synchronizes both carriers. \textbf{Delivery Closure} requires the
final artifact to satisfy the applicable delivery or submission contract.
Figure~\ref{fig:closure-examples}(c) contrasts an overlapping title and body
with a clean, readable composition. Repairs must also retain valid content:
resolving citations must not delete cited claims, synchronizing values must not
discard linked prose, and repairing overlap must preserve both the title and
body. We call this cross-cutting constraint \textbf{Preservation}.

\runinheading{Task taxonomy.}
TexAgentBench's public evaluation set, Test-750, contains 750 repository-level
cases in six task families. Five are organized by primary
repository operation: Project Understanding (PU), Content Generation (CG),
Compilation Repair (CR), Typesetting and Formatting (TF), and Global
Consistency and Synchronization (GCS). The sixth, End-to-End Repository
Closure (E2E), contains tasks whose contracts require composing multiple
terminal obligations. Submission Readiness Review is a representative E2E
task.

\begin{figure}[t]
\centering
\includegraphics[width=\columnwidth]{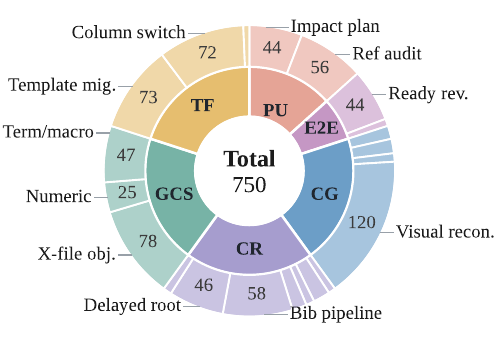}
\caption{Subtype distribution in Test-750. The inner ring groups the 750 cases
into six task families (PU 100, E2E 50, and 150 each for CG, CR, GCS, and TF);
the outer ring shows task subtypes, with sector areas proportional to case
counts and labels for the 11 largest subtypes (663 of 750 cases).}
\label{fig:task-taxonomy}
\end{figure}

Figure~\ref{fig:task-taxonomy} summarizes the family and subtype distribution in
Test-750. The cases use 328 source artifacts (323 arXiv repositories and five
DOCX fixtures), averaging 2.29 cases per source artifact; source artifacts may
span families.

Subtype design was informed by two complementary sources. Canonical LaTeX
references motivate recurring mechanisms such as multi-file organization,
macro and bibliography management, cross-reference resolution, and
compilation workflows~\cite{lamport1994latex,mittelbach2023latexcompanion,knuth1984texbook}.
Real-world paper repositories motivate maintenance subtypes such as venue
template conversion, column-mode changes, delayed build repair, and
cross-artifact result synchronization. The six families categorize cases by
the primary operation or composition specified by the task instruction.
Subtypes are separated only when the required evidence, principal operation,
or terminal verification criterion changes.

\subsection{Case Construction, Quality Control, and Evaluator Validation}
\label{sec:case-construction}

\runinheading{Task instructions and file discovery.}
Each case specifies the expected outcome and constraints in natural language.
The agent inspects the repository, identifies relevant files, and determines
how to complete the task within the given constraints.

\runinheading{Construction validation and benchmark freeze.}
We review and validate all cases before freezing the benchmark. For each case,
we check that the reference solution works, that the task cannot be completed
by an unintended shortcut, that the project builds and renders reliably, and
that the evaluator checks the requirements stated in the task. We also verify
that every scoring requirement can be traced to a stated task requirement. An
independent GPT-5.5 reviewing agent audits all 750 cases, and the author audits
a random sample of 250 cases. When a defect is found, we fix and recheck the
case or remove it. We freeze the cases, task instructions, Completion trees,
and evaluators before skill evolution and final skill selection.

\runinheading{Case-validity and evaluator audits.}
Two LaTeX-proficient experts independently audited a blinded random sample of
50 cases for clarity, solvability, reference correctness, requirement
traceability, evaluator--scope alignment, and artifact completeness; a third
expert adjudicated disagreements. The experts agreed on 44 of 50 overall
case-validity labels (88.0\%; weighted Cohen's $\kappa=0.694$), and the six
disagreements were adjudicated. Observed defects were corrected and
independently re-audited before final evaluation. In a separate three-expert
audit of 80 case-level AI evaluations (20 each from PU, CG, TF, and E2E),
GPT-5.5 was compared with adjudicated human scores; the MAE was 0.042 for PU,
0.051 for CG, 0.069 for TF, and 0.034 for E2E.
These are the only four families that use an LLM judge; CR and GCS use
deterministic script-based evaluation and are therefore excluded from this MAE audit.

\subsection{Terminal-State Evaluation and Metrics}
\label{sec:metrics}

Completion is the primary terminal metric; Tokens per Completion Point (TCP)
measures solver-side token efficiency. Completion aggregates weighted binary
and graded terminal evidence for requested-outcome correctness and the
family-specific Run Closure, Synchronization Closure, Delivery Closure, and
Preservation obligations relevant to each case.

Before solver evaluation, each case is assigned a frozen family-specific
Completion tree whose leaves, evidence sources, scoring criteria, weights, and
denominator rules are fixed. Binary leaves return deterministic scores in
\(\{0,1\}\), whereas graded leaves return scores in \([0,1]\) from predefined
criteria. Some leaf scores are produced by an LLM judge. Inspired by
PaperBench~\cite{starace2025paperbench}, Completion is computed as a weighted
combination of the applicable leaf scores. Checks vary by task family: compilation repair checks build diagnostics, while
global consistency checks agreement across linked artifacts. We do not use a single pass/fail rule across all
terminal-state properties, because it can count the same failure more than once
or hide performance on unaffected dimensions. Instead, each issue affects only
its relevant leaves, and Completion provides a continuous measure of the final
repository state.

Family-specific Completion trees instantiate the terminal-state properties relevant
to each case; the conceptual framework does not imply that every case has
leaves for all three closures.

\runinheading{Representative Completion tree.}
An E2E submission-readiness case illustrates how task requirements map to
four scoring branches:
\textbf{Run Closure (3 leaves):} the authoritative build produces the expected
artifact, required diagnostic classes are resolved, and required build passes
reach a stable state.
\textbf{Synchronization Closure (3 leaves):} required source--render objects
agree, cross-file references and metadata are consistent, and declared stale
carriers are cleared.
\textbf{Delivery Closure (5 leaves):} venue identity and footer are correct,
required sections and keywords are present, anonymity and privacy checks pass,
the final PDF passes integrity and layout checks, and required local submission
artifacts are valid.
\textbf{Preservation (4 leaves):} protected semantic units are retained,
unrelated structure and references are preserved, changes stay within the
authorized scope, and no temporary or generated artifacts remain.

Each branch score $C_{\mathrm{run}}$, $C_{\mathrm{sync}}$,
$C_{\mathrm{delivery}}$, or $C_{\mathrm{preservation}}\in[0,1]$ is the mean of
its applicable leaf scores. The overall score is
\[
\begin{aligned}
\mathrm{Completion} ={}& 0.25C_{\mathrm{run}} + 0.20C_{\mathrm{sync}} \\
&+ 0.40C_{\mathrm{delivery}} + 0.15C_{\mathrm{preservation}}.
\end{aligned}
\]
These weights were selected as the best-performing candidate configuration for
this task category on the validation set and fixed before final evaluation.
Other cases use only the branches and leaves relevant to their task requirements.

TCP normalizes solver-side interaction cost by the achieved Completion score:
\[
\mathrm{TCP}(F,S)=
\frac{\sum_{c\in F}\sum_{r=1}^{3}\sum_{t=1}^{R_{c,r}}\mathrm{tokens}_{c,r,t}}
{\sum_{c\in F}\sum_{r=1}^{3}\mathrm{Completion}_{c,r}}.
\]
Here \(F\) is a family, \(S\) an agent--model configuration, \(c\) a case, \(r\) one of the
three runs for that case, and \(R_{c,r}\) its number of interaction turns.
\(\mathrm{tokens}_{c,r,t}\) is the provider-reported solver-side input and
output usage in turn \(t\), while \(\mathrm{Completion}_{c,r}\) is the final
Completion score for that case--run. Evaluator calls, compilation, and
post-hoc scoring are excluded. Completion is fractional; lower TCP is better
and a zero denominator is undefined.

\section{TexAgent-Skills: Failure-Driven Skill Evolution}
\label{sec:skill-library}

\runinheading{Development set.}
Development-250 splits 240 LaTeX cases by repository into 120 for revision,
60 for screening candidates, and 60 for comparing frozen skills.
Ten DOCX cases are excluded from evolution. Test-750 uses separate source
repositories and is evaluated after skill freeze.

\runinheading{Shared skill workflow.}
TexAgent-Skills is a unified package for repository-level document authoring
and maintenance across all six LaTeX task families in TexAgentBench. In Ours, its shared
entry point selects a family skill from the public task requirements and loads
an auxiliary skill as needed. The package follows a common workflow:
(1) reconstruct the task requirements and repository constraints,
(2) locate the files that own the relevant content and the artifacts that depend
on them, (3) make a bounded change, (4) verify Run Closure, (5) verify
Synchronization Closure, (6) verify Delivery Closure where applicable, and
(7) inspect the final diff and check Preservation constraints.

\runinheading{Failure-driven skill evolution.}
During development, we run the current skill $K_t$ on the Development-250
revision cases and collect task traces and evaluation feedback. In each round,
a fixed evolution skill groups failures across repositories by root cause
and proposes a revision for the most consequential recurring problem.
Patch adds missing local instructions or corrects faulty ones.
Refactor revises the diagnostic order, workflow, or stopping criteria.
Mechanize incorporates operations or checks that can be automated reliably.

We test each candidate on trigger cases and the repository-disjoint screening holdout.
It replaces $K_t$ only if it repairs the target failure, introduces no new
hard closure failure, meets Completion and TCP criteria, and passes leakage
checks. Frozen skills exclude case identifiers,
target strings, reference patches, leaf weights, and evaluator-specific rules.

\section{Experiments and Results}
\label{sec:experiments}

\subsection{Experimental Setup}
\label{sec:evaluation-protocol}

\begin{figure*}[t]
\begin{minipage}[t]{\columnwidth}
\centering
\includegraphics[width=\columnwidth]{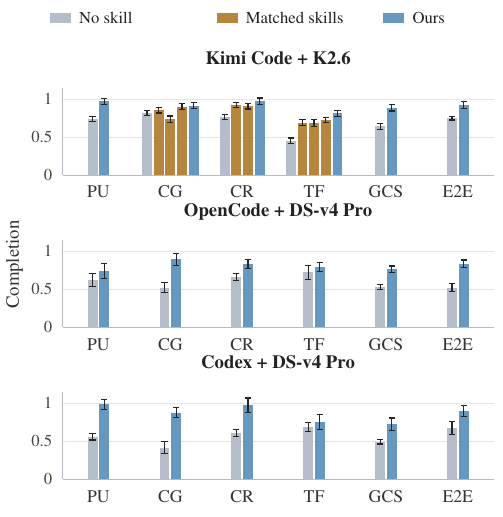}
\caption{Test-750 Completion across task families and agent--model
configurations. Bars run from No skill through matched skills to Ours.
Error bars show one sample standard deviation across three runs.}
\label{fig:test750-results}
\end{minipage}\hfill
\begin{minipage}[t]{\columnwidth}
\centering
\includegraphics[width=\columnwidth]{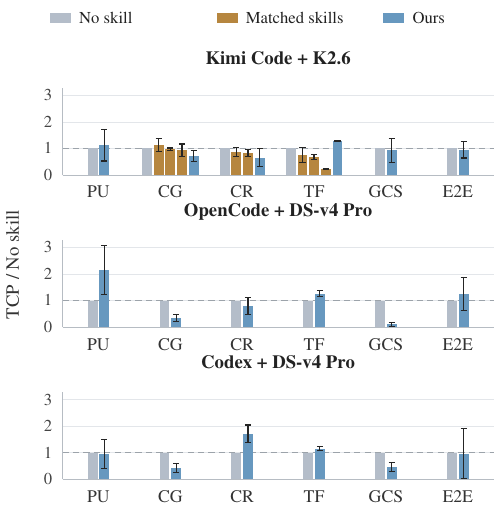}
\caption{Test-750 TCP relative to the fixed No skill baseline
(1; lower is better), with conditions ordered as in Figure~\ref{fig:test750-results}.
Error bars show one sample standard deviation across three runs,
scaled by the same baseline.}
\label{fig:test750-tcp}
\end{minipage}
\end{figure*}

\runinheading{Shared comparison controls.}
Figures~\ref{fig:test750-results} and~\ref{fig:test750-tcp} and
Table~\ref{tab:external80-results} use three runs per case and condition.
Within each comparison, repositories, task instructions, agent--model
configuration, tools, and run allocation are held fixed.

On Test-750, all task families compare No skill with TexAgent-Skills.
Under Kimi Code + K2.6, CG, CR, and TF also include public baseline skills.
In plotting order, the baselines are
latex-document~\cite{latex_document_skill},
results-backfill~\cite{latex_paper_skills}, and
pdf2tex~\cite{awesome_latex_skills} for CG;
paper-compile~\cite{paper_compile_skill} and
latex-rescue~\cite{awesome_latex_skills} for CR; and
paperfit-vto~\cite{paperfit_repository},
latex-fmt~\cite{awesome_latex_skills}, and latex-document for TF.

For each configuration and task family, Figure~\ref{fig:test750-tcp} uses
No skill TCP as a fixed baseline, shown at 1. Error bars for the other
conditions show sample standard deviations scaled by this baseline.

\subsection{RQ1: Failure Modes and Skill Effectiveness}

\runinheading{RQ1 protocol.}
On Test-750, we measure Completion (primary) and TCP with Kimi Code + K2.6,
OpenCode + DS-v4 Pro, and Codex + DS-v4 Pro. We compare Ours with No skill
and applicable baseline skills.

\runinheading{Completion and cost.}
TexAgent-Skills achieves the highest mean Completion in every family across
all three configurations. Targeted diagnosis can reduce trial and error in
build repair, while layout fixes often require repeated page checks and edits.
With Kimi Code + K2.6, Completion rises in both families, while TCP falls for
build repair and rises for typesetting (Figures~\ref{fig:test750-results} and~\ref{fig:test750-tcp}).

\runinheading{Failure modes.}
Local success can leave terminal requirements unmet. For Run Closure, a later
build may expose another fault after the first error is fixed. For
Synchronization Closure, a linked table may retain an old value after the text
is updated. For Delivery Closure, a readable PDF may still violate anonymity
requirements. For Preservation, a correct edit may alter unrelated content.
TexAgent-Skills verifies the applicable requirements before stopping.

\begin{table*}[!t]
\centering
\small
\setlength{\tabcolsep}{0pt}
\begin{tabular*}{\textwidth}{@{\extracolsep{\fill}}llclrrr@{}}
\toprule
Benchmark & Matched skill & $N$ & Metric & No skill & Baseline skill & Ours \\
\midrule
\multirow{1}{*}{TeXpert}
  & \multirow{1}{*}{\emph{latex-document}} & \multirow{1}{*}{15}
  & Accuracy $\uparrow$ & 0.600 (0.0000) & \textbf{0.800 (0.0178)} & \textbf{0.800 (0.0000)} \\
\addlinespace[2pt]
\multirow{2}{*}{Struc-Bench}
  & \multirow{2}{*}{\emph{latex-document}} & \multirow{2}{*}{10}
  & Content H-Score $[0,3]\uparrow$ & 1.536 (0.2133) & 1.536 (0.2133) & \textbf{1.670 (0.1765)} \\
  & & & Structure H-Score $[0,4]\uparrow$ & 1.400 (0.1111) & 1.400 (0.1111) & \textbf{1.500 (0.2500)} \\
\addlinespace[2pt]
\multirow{2}{*}{DaTikZ-v3}
  & \multirow{2}{*}{\emph{latex-document}} & \multirow{2}{*}{10}
  & CLIPScore $\uparrow$ & 0.345 (0.0004) & 0.246 (0.0180) & \textbf{0.482 (0.0005)} \\
  & & & TeX edit distance $\downarrow$ & 0.614 (0.0004) & \textbf{0.518 (0.0098)} & 0.546 (0.0003) \\
\addlinespace[2pt]
\multirow{2}{*}{Image2Struct}
  & \multirow{2}{*}{\emph{pdf2tex}} & \multirow{2}{*}{20}
  & Compile success $\uparrow$ & 0.650 (0.0025) & 0.650 (0.0025) & \textbf{0.750 (0.0025)} \\
  & & & Earth Mover similarity $\uparrow$ & 0.518 (0.0002) & 0.536 (0.0011) & \textbf{0.545 (0.0002)} \\
\addlinespace[2pt]
\multirow{4}{*}{PaperFit}
  & \multirow{4}{*}{\emph{paperfit-vto}} & \multirow{4}{*}{25}
  & Compile/render success $\uparrow$ & 0.800 (0.0256) & \textbf{1.000 (0.0000)} & \textbf{1.000 (0.0000)} \\
  & & & VLM visual score $[0,5]\uparrow$ & 2.800 (0.0625) & 2.080 (0.4117) & \textbf{3.020 (0.0423)} \\
  & & & Program score $[0,5]\uparrow$ & 3.200 (0.4444) & 3.952 (0.0009) & \textbf{4.432 (0.0927)} \\
  & & & Page-budget hit rate $\uparrow$ & 0.000 (0.0000) & 0.800 (0.0256) & \textbf{1.000 (0.0000)} \\
\bottomrule
\end{tabular*}
\caption{Selected External-80 metrics on their original scales under Kimi Code
+ K2.6. Cells report the mean and sample variance (in parentheses) across
three runs. Bold marks the best mean in each row, including ties.
$N$ is the number of cases. Benchmarks: TeXpert~\citeyearpar{kale2025texpert},
Struc-Bench~\citeyearpar{tang2024strucbench},
DaTikZ-v3~\citeyearpar{datikzv3_dataset},
Image2Struct~\citeyearpar{roberts2024image2struct}, and
PaperFit~\citeyearpar{yu2026paperfit}. Matched skills:
\emph{latex-document}~\citeyearpar{latex_document_skill},
\emph{pdf2tex}~\citeyearpar{awesome_latex_skills}, and
\emph{paperfit-vto}~\citeyearpar{yu2026paperfit}. CLIPScore
follows~\citet{hessel2021clipscore}.}
\label{tab:external80-results}
\end{table*}

\runinheading{Fixed-guidance comparison.}
With Codex + DeepSeek-V4-Pro, we compare four conditions in a supplemental
evaluation covering all six families. Simple Checklist lists basic checks.
Static-Strong is an unevolved skill with verification steps for all three
closures and Preservation. Averaged equally across families, Completion is 0.6439 for
No skill, 0.7040 for Simple Checklist, 0.7204 for Static-Strong, and 0.8552
for TexAgent-Skills.

\runinheading{Single-to-double-column case.}
The four conditions differ in how they handle equations after the column
switch. No skill left equations overflowing. Simple Checklist split some
equations but left overflow and introduced first-page overlap and missing
references. Static-Strong eliminated overflow warnings from the build log,
yet equations still intruded into the adjacent column. TexAgent-Skills
instructs the agent to fit equations to the active column width and recheck
affected pages. Its final PDF showed no equation overflow.
It guides repairs with LaTeX knowledge and procedures, while reliable closed-loop checks continually verify and correct results.

\runinheading{Independent human outcome evaluation.}
Two blinded LaTeX experts scored 60 Test-750 cases drawn from all six families
on \([0,1]\), with adjudication of disagreements
(pre-adjudication \(\mathrm{ICC}(2,1)=0.87\)). TexAgent-Skills scored 0.856
versus 0.691 for No skill. On CG--CR--TF cases
with a matched baseline skill, the scores were 0.867 versus 0.788.

\subsection{RQ2: Transfer to External LaTeX Benchmarks}
\label{sec:external-transfer}

\runinheading{RQ2 protocol.}
External-80 compares No skill, the matched baseline skill, and TexAgent-Skills
under Kimi Code + K2.6. Table~\ref{tab:external80-results} follows the source benchmarks' metric
definitions. Image2Struct assigns zero rendering similarity on compilation failure.

\runinheading{External transfer and baseline skill comparison.}
The gains across the five independent benchmarks are selective rather than
uniform: the TexAgent-Skills package improves several structural, rendering, and delivery
metrics over No skill, while the matched baseline skills remain better on
DaTikZ-v3 source similarity and tie TexAgent-Skills on TeXpert accuracy. These
results show that the repository-level workflow transfers beyond Test-750 but
complements rather than replaces task-specific skills.

\subsection{Failure-Conditioned Skill Evolution}
\label{sec:revision-policies}

\begin{figure}[!ht]
\centering
\includegraphics[width=\columnwidth]{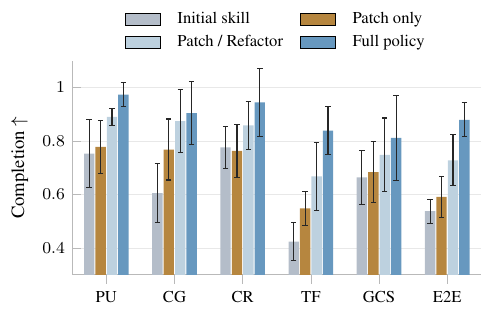}
\caption{Revision policies after five rounds on 60 held-out cases
(10 per family; three runs per case and condition). Bars show mean
Completion; error bars show one run-level standard deviation. The three policies evolve
independently from the same initial skill. Within each family, bars are ordered as Initial skill, Patch only, Patch / Refactor, and Full policy. The vertical axis is truncated to 0.30--1.10; all error bars are shown in full.}
\label{fig:revision-policies}
\end{figure}

\runinheading{Experimental setup.}
We compare \textbf{Initial skill} ($K_0$), \textbf{Patch only} (instruction edits),
\textbf{Patch / Refactor} (also workflow changes), and \textbf{Full policy}
(also executable operations or checks). The three policies evolve independently
from $K_0$ under identical settings and budgets. All four conditions are evaluated
using Kimi Code + K2.6; Figure~\ref{fig:revision-policies} specifies the evaluation scale.

Full policy achieves the highest mean Completion in all six task families
(Figure~\ref{fig:revision-policies}). It matches failure causes to appropriate
interventions: Patch corrects errors and omissions in rules, Refactor adjusts
the order of checks and transitions between stages, and Mechanize turns
reliably detectable requirements into executable checks. These operations
act at the instruction, workflow, and execution levels, respectively,
translating failure feedback into concrete behavioral improvements.

\runinheading{Evolution case study.}
The task was to fix a compilation error while keeping author comments hidden
in the final PDF. An early version of the skill told the agent to
\emph{prioritize fixing the first root error}, which led it to repair only
the command that triggered the error, leaving the comments visible.
In response, we adjusted the diagnostic order and incorporated the comment-hiding
requirement into the completion criteria. The agent then corrected the
underlying setting, improving Completion from 0.525 to 1.000.
This case shows how failure feedback can reveal task constraints omitted
by existing rules and guide revisions so that repairs address the complete
task requirements.

\section{Discussion, Limitations, and Conclusion}
\label{sec:analysis}

Our results suggest two lessons for LaTeX authoring agents. First, stopping
criteria should reflect the complete task requirements: successful compilation
alone does not establish cross-file consistency, submission readiness, or
preservation of valid content. Second, failure feedback can help maintain skill
rules by identifying incorrect instructions and updating rules that become
outdated as task conditions change.

Limitations remain: high weighted Completion can mask violations of critical
requirements; external evaluation covers only 80 cases across five benchmarks;
and evolution is evaluated at a fixed five-round budget. Broader transfer and
the effects of evolution budget remain open.

\subsection*{Use of AI Tools}
The authors used AI tools for language editing, LaTeX checks, and figure formatting. All changes were reviewed by the authors, who take responsibility for the final paper.

\clearpage
\section*{Acknowledgments}
This work was supported by the National Natural Science Foundation of China under Grant No. 72542016. This work was also supported in part by the Beijing Natural Science Foundation under Grant No. QY26048 and the Zhongguancun Academy Project under Grant No. C20250401.

\bibliography{references}

\begin{thebibliography}{35}
\providecommand{\natexlab}[1]{#1}

\bibitem[{{Awesome LaTeX Skills Contributors}(2026)}]{awesome_latex_skills}
{Awesome LaTeX Skills Contributors}. 2026.
\newblock Awesome {LaTeX} Skills.
\newblock \url{https://github.com/Calix-L/awesome-latex-skills}.

\bibitem[{Blecher(2022)}]{blecher2022latexocr}
Blecher, L. 2022.
\newblock {LaTeX-OCR}: Using a {ViT} to Convert Images of Equations into
  {LaTeX} Code.
\newblock \url{https://github.com/lukas-blecher/LaTeX-OCR}.

\bibitem[{Blecher et~al.(2024)Blecher, Cucurull, Scialom, and
  Stojnic}]{blecher2023nougat}
Blecher, L.; Cucurull, G.; Scialom, T.; and Stojnic, R. 2024.
\newblock Nougat: Neural Optical Understanding for Academic Documents.
\newblock In \emph{The Twelfth International Conference on Learning
  Representations}.

\bibitem[{Deng et~al.(2017)Deng, Kanervisto, Ling, and Rush}]{deng2016markup}
Deng, Y.; Kanervisto, A.; Ling, J.; and Rush, A.~M. 2017.
\newblock Image-to-markup generation with coarse-to-fine attention.
\newblock In \emph{Proceedings of the 34th International Conference on Machine
  Learning - Volume 70}.

\bibitem[{Gangwani, Sen, and Bansal(2025)}]{gangwani2025latexbench}
Gangwani, I.; Sen, S.; and Bansal, A. 2025.
\newblock LaTe{XB}ench: Judge-Only Evaluation of LaTeX Generation, Minimal-Edit
  Compliance, and Blind Contrast Errors.
\newblock In \emph{NeurIPS 2025 Workshop on Evaluating the Evolving LLM
  Lifecycle: Benchmarks, Emergent Abilities, and Scaling}.

\bibitem[{Hai, Nguyen, and Bui(2025)}]{hai2024repoexec}
Hai, N.~L.; Nguyen, D.~M.; and Bui, N. D.~Q. 2025.
\newblock On the Impacts of Contexts on Repository-Level Code Generation.
\newblock In \emph{Findings of the Association for Computational Linguistics:
  NAACL 2025}.

\bibitem[{Hessel et~al.(2021)Hessel, Holtzman, Forbes, Le~Bras, and
  Choi}]{hessel2021clipscore}
Hessel, J.; Holtzman, A.; Forbes, M.; Le~Bras, R.; and Choi, Y. 2021.
\newblock {CLIPScore}: A Reference-Free Evaluation Metric for Image Captioning.
\newblock In \emph{Proceedings of the 2021 Conference on Empirical Methods in
  Natural Language Processing}, 7514--7528.

\bibitem[{Jimenez et~al.(2024)Jimenez, Yang, Wettig, Yao, Pei, Press, and
  Narasimhan}]{jimenez2024swebenchlanguagemodelsresolve}
Jimenez, C.~E.; Yang, J.; Wettig, A.; Yao, S.; Pei, K.; Press, O.; and
  Narasimhan, K. 2024.
\newblock SWE-bench: Can Language Models Resolve Real-world Github Issues?
\newblock In \emph{International Conference on Learning Representations}.

\bibitem[{Jung et~al.(2024{\natexlab{a}})Jung, Hyeon, Kwon, Kim, Ryu, Lee, and
  Do}]{jung2024mathbridge}
Jung, K.; Hyeon, S.; Kwon, J.~Y.; Kim, N.-J.; Ryu, H.~G.; Lee, H.-J.; and Do,
  J. 2024{\natexlab{a}}.
\newblock MathBridge: A Large Corpus Dataset for Translating Spoken
  Mathematical Expressions into {\LaTeX} Formulas for Improved Readability.
\newblock arXiv:2408.07081.

\bibitem[{Jung et~al.(2024{\natexlab{b}})Jung, Kim, Ryu, Hyeon, Lee, and
  Lee}]{jung2024texbleu}
Jung, K.; Kim, N.-J.; Ryu, H.; Hyeon, S.; Lee, S.-J.; and Lee, H.-J.
  2024{\natexlab{b}}.
\newblock TeXBLEU: Automatic Metric for Evaluate LaTeX Format.
\newblock arXiv:2409.06639.

\bibitem[{Kale and Nadadur(2025)}]{kale2025texpert}
Kale, S.; and Nadadur, V. 2025.
\newblock {T}e{X}pert: A Multi-Level Benchmark for Evaluating LaTeX Code
  Generation by {LLM}s.
\newblock In \emph{Proceedings of the Fifth Workshop on Scholarly Document
  Processing (SDP 2025)}.

\bibitem[{Knuth(1984)}]{knuth1984texbook}
Knuth, D.~E. 1984.
\newblock \emph{The {TeXbook}}.
\newblock Addison-Wesley.

\bibitem[{Lamport(1994)}]{lamport1994latex}
Lamport, L. 1994.
\newblock \emph{{LaTeX}: A Document Preparation System}.
\newblock Addison-Wesley, 2 edition.

\bibitem[{{latex-arxiv-SKILL Contributors}(2026)}]{latex_arxiv_skill}
{latex-arxiv-SKILL Contributors}. 2026.
\newblock latex-arxiv-SKILL: LaTeX Agent Skill for arXiv ML/AI Review Papers.
\newblock \url{https://github.com/appautomaton/latex-arxiv-SKILL}.

\bibitem[{{latex-document-skill Contributors}(2026)}]{latex_document_skill}
{latex-document-skill Contributors}. 2026.
\newblock latex-document-skill: Universal LaTeX Document Skill for Claude Code.
\newblock \url{https://github.com/ndpvt-web/latex-document-skill}.

\bibitem[{{latex-paper-skills Contributors}(2026)}]{latex_paper_skills}
{latex-paper-skills Contributors}. 2026.
\newblock latex-paper-skills: Skills for {LaTeX} Paper Authoring.
\newblock \url{https://github.com/yunshenwuchuxun/latex-paper-skills}.

\bibitem[{Liu, Xu, and McAuley(2024)}]{liu2023repobench}
Liu, T.; Xu, C.; and McAuley, J. 2024.
\newblock RepoBench: Benchmarking Repository-Level Code Auto-Completion
  Systems.
\newblock In \emph{International Conference on Learning Representations}.

\bibitem[{Mittelbach and Fischer(2023)}]{mittelbach2023latexcompanion}
Mittelbach, F.; and Fischer, U. 2023.
\newblock \emph{The {LaTeX} Companion}.
\newblock Addison-Wesley, 3 edition.
\newblock Parts I and II.

\bibitem[{{NLLG}(2026)}]{datikzv3_dataset}
{NLLG}. 2026.
\newblock {DaTikZ-v3}: Caption-to-TikZ Dataset.
\newblock Hugging Face dataset.
  \url{https://huggingface.co/datasets/nllg/datikz-v3}.

\bibitem[{{OpenRaiser}(2026)}]{paperfit_repository}
{OpenRaiser}. 2026.
\newblock {PaperFit}: Vision-in-the-Loop Typesetting Optimization.
\newblock \url{https://github.com/OpenRaiser/PaperFit}.

\bibitem[{Poznanski et~al.(2025)Poznanski, Rangapur, Borchardt, Dunkelberger,
  Wilhelm, Lo, and Soldaini}]{poznanski2025olmocr}
Poznanski, J.; Rangapur, A.; Borchardt, J.; Dunkelberger, J.; Wilhelm, C.; Lo,
  K.; and Soldaini, L. 2025.
\newblock olm{OCR}: Unlocking Trillions of Tokens in {PDF}s with Vision
  Language Models.
\newblock In \emph{Championing Open-source DEvelopment in ML Workshop @
  ICML25}.

\bibitem[{Roberts et~al.(2024)Roberts, Lee, Wong, Yasunaga, Mai, and
  Liang}]{roberts2024image2struct}
Roberts, J.~S.; Lee, T.; Wong, C.~H.; Yasunaga, M.; Mai, Y.; and Liang, P.
  2024.
\newblock {Image2Struct}: Benchmarking Structure Extraction for Vision-Language
  Models.
\newblock In \emph{Advances in Neural Information Processing Systems},
  115058--115097.

\bibitem[{Song et~al.(2026{\natexlab{a}})Song, Song, Pfister, and
  Yoon}]{song2026paperorchestra}
Song, Y.; Song, Y.; Pfister, T.; and Yoon, J. 2026{\natexlab{a}}.
\newblock {PaperOrchestra}: A Multi-Agent Framework for Automated {AI} Research
  Paper Writing.
\newblock arXiv:2604.05018.

\bibitem[{Song et~al.(2026{\natexlab{b}})Song, Song, Pfister, and
  Yoon}]{song2026paperwritingbench}
Song, Y.; Song, Y.; Pfister, T.; and Yoon, J. 2026{\natexlab{b}}.
\newblock {PaperWritingBench}.
\newblock Hugging Face dataset.
\newblock Benchmark introduced with PaperOrchestra, arXiv:2604.05018.

\bibitem[{Starace et~al.(2025)Starace, Jaffe, Sherburn, Aung, Chan, Maksin,
  Dias, Mays, Kinsella, Thompson, Heidecke, Glaese, and
  Patwardhan}]{starace2025paperbench}
Starace, G.; Jaffe, O.; Sherburn, D.; Aung, J.; Chan, J.~S.; Maksin, L.; Dias,
  R.; Mays, E.; Kinsella, B.; Thompson, W.; Heidecke, J.; Glaese, A.; and
  Patwardhan, T. 2025.
\newblock {PaperBench}: Evaluating {AI}'s Ability to Replicate {AI} Research.
\newblock In \emph{Proceedings of the 42nd International Conference on Machine
  Learning}, volume 267 of \emph{Proceedings of Machine Learning Research},
  56843--56873. PMLR.

\bibitem[{Tang et~al.(2024)Tang, Zong, Phang, Zhao, Zhou, Cohan, and
  Gerstein}]{tang2024strucbench}
Tang, X.; Zong, Y.; Phang, J.; Zhao, Y.; Zhou, W.; Cohan, A.; and Gerstein, M.
  2024.
\newblock {Struc-Bench}: Are Large Language Models Good at Generating Complex
  Structured Tabular Data?
\newblock In \emph{Proceedings of the 2024 Conference of the North American
  Chapter of the Association for Computational Linguistics: Human Language
  Technologies}, 12--34.

\bibitem[{Wang et~al.(2025{\natexlab{a}})Wang, Li, Song, Xu, Tang, Zhuge, Pan,
  Song, Li, Singh, Tran, Li, Ma, Zheng, Qian, Shao, Muennighoff, Zhang, Hui,
  Lin, Brennan, Peng, Ji, and Neubig}]{wang2024openhands}
Wang, X.; Li, B.; Song, Y.; Xu, F.~F.; Tang, X.; Zhuge, M.; Pan, J.; Song, Y.;
  Li, B.; Singh, J.; Tran, H.~H.; Li, F.; Ma, R.; Zheng, M.; Qian, B.; Shao,
  Y.; Muennighoff, N.; Zhang, Y.; Hui, B.; Lin, J.; Brennan, R.; Peng, H.; Ji,
  H.; and Neubig, G. 2025{\natexlab{a}}.
\newblock OpenHands: An Open Platform for {AI} Software Developers as
  Generalist Agents.
\newblock In \emph{The Thirteenth International Conference on Learning
  Representations}.

\bibitem[{Wang et~al.(2025{\natexlab{b}})Wang, Mao, Fried, and
  Neubig}]{wang2025agentworkflowmemory}
Wang, Z.~Z.; Mao, J.; Fried, D.; and Neubig, G. 2025{\natexlab{b}}.
\newblock Agent Workflow Memory.
\newblock In \emph{Proceedings of the 42nd International Conference on Machine
  Learning}, volume 267 of \emph{Proceedings of Machine Learning Research},
  63897--63911. PMLR.

\bibitem[{Xia et~al.(2024)Xia, Deng, Dunn, and Zhang}]{xia2024agentless}
Xia, C.~S.; Deng, Y.; Dunn, S.; and Zhang, L. 2024.
\newblock Agentless: Demystifying LLM-based Software Engineering Agents.
\newblock ArXiv:2407.01489.

\bibitem[{Xu, Ding, and Wang(2025)}]{xu2025chatpd}
Xu, A.; Ding, R.; and Wang, L. 2025.
\newblock {ChatPD}: An {LLM}-driven Paper-Dataset Networking System.
\newblock In \emph{Proceedings of the 31st ACM SIGKDD Conference on Knowledge
  Discovery and Data Mining V.2}, 5106--5116. Association for Computing
  Machinery.

\bibitem[{Yang et~al.(2024)Yang, Jimenez, Wettig, Lieret, Yao, Narasimhan, and
  Press}]{yang2024sweagent}
Yang, J.; Jimenez, C.~E.; Wettig, A.; Lieret, K.; Yao, S.; Narasimhan, K.; and
  Press, O. 2024.
\newblock SWE-agent: Agent-Computer Interfaces Enable Automated Software
  Engineering.
\newblock In \emph{Advances in Neural Information Processing Systems}.
\newblock ArXiv:2405.15793.

\bibitem[{Yang, Li, and Li(2026)}]{paper_compile_skill}
Yang, R.; Li, Y.; and Li, S. 2026.
\newblock {ARIS}: Autonomous Research via Adversarial Multi-Agent
  Collaboration.
\newblock Paper-compile module:
  \url{https://github.com/wanshuiyin/Auto-claude-code-research-in-sleep/tree/main/skills/paper-compile},
  arXiv:2605.03042.

\bibitem[{Yu et~al.(2026)Yu, Xu, Jiang, Cheng, Jia, Li, He, Wei, and
  Tan}]{yu2026paperfit}
Yu, B.; Xu, X.; Jiang, J.; Cheng, J.; Jia, C.; Li, S.; He, C.; Wei, J.; and
  Tan, C. 2026.
\newblock {PaperFit}: Vision-in-the-Loop Typesetting Optimization for
  Scientific Documents.
\newblock arXiv:2605.10341.

\bibitem[{Zhao et~al.(2024)Zhao, Huang, Xu, Lin, Liu, and
  Huang}]{zhao2024expel}
Zhao, A.; Huang, D.; Xu, Q.; Lin, M.; Liu, Y.-J.; and Huang, G. 2024.
\newblock {ExpeL}: {LLM} Agents Are Experiential Learners.
\newblock In \emph{Proceedings of the AAAI Conference on Artificial
  Intelligence}, volume~38, 19632--19642.

\bibitem[{Zhu et~al.(2025)Zhu, Wang, Xv, Xing, Huo, Tian, Du, Yang, Zhang,
  Xiao, and Zhu}]{zhu2025latextrans}
Zhu, Z.; Wang, C.; Xv, H.; Xing, S.; Huo, Y.; Tian, F.; Du, Q.; Yang, D.;
  Zhang, C.; Xiao, T.; and Zhu, J. 2025.
\newblock {LaTeXTrans}: Structured {LaTeX} Translation with Multi-Agent
  Coordination.
\newblock arXiv:2508.18791.

\end{thebibliography}
\end{document}